\documentclass[letterpaper]{article} 
\usepackage[preprint]{aaai2027}
\usepackage[hyphens]{url}  
\usepackage{graphicx} 
\usepackage{natbib}  
\usepackage{caption} 
\usepackage{soul}
\setul{0.15ex}{0.25pt}
\usepackage[hidelinks]{hyperref}
\usepackage{algorithm}
\usepackage{algorithmic}

\usepackage{newfloat}
\usepackage{listings}
\DeclareCaptionStyle{ruled}{labelfont=normalfont,labelsep=colon,strut=off} 
\floatstyle{ruled}
\newfloat{listing}{tb}{lst}{}
\floatname{listing}{Listing}

\usepackage{booktabs}

\usepackage{amsmath}
\usepackage{amsfonts}
\usepackage{fontawesome5}
\usepackage{gensymb}
\newcommand{\WMPSF}{\textsc{WMPSF}}
\newcommand{\WMPSFH}{\textsc{WMPSF-H}}
\newcommand{\WMPSFL}{\textsc{WMPSF-L}}
\newcommand{\Value}{\textsc{Value}}
\newcommand{\Unfiltered}{\textsc{Unfiltered}}
\newcommand{\Right}{\textsc{Right}}
\newcommand{\Left}{\textsc{Left}}
\newcommand{\Learned}{\textsc{Learned}}
\title{World Model Predictive Safety Filtering}

\author{
    Madison Bland\equalcontrib\textsuperscript{\dag},
    Albert Lin\equalcontrib\textsuperscript{\ddag},
    Joseph Bruno\textsuperscript{\S},
    Somil Bansal\textsuperscript{\ddag},
    Jaime Fern\'{a}ndez Fisac\textsuperscript{\dag}
}

\affiliations{
    \textsuperscript{\dag}
    Department of Electrical and Computer Engineering,
    Princeton University\\
    \textsuperscript{\ddag}
    Department of Aeronautics and Astronautics,
    Stanford University\\
    \textsuperscript{\S}
    Department of Mechanical Engineering,
    Temple University
}

\begin{document}
\clearpage


\newtheorem{theorem}{Theorem}
\newtheorem{proposition}{Proposition}
\newtheorem{lemma}{Lemma}
\newtheorem{corollary}{Corollary}
\newtheorem{claim}{Claim}
\newtheorem{definition}{Definition}
\newtheorem{assumption}{Assumption} 
\newtheorem{remark}{Remark}

\newcommand{\reals}{\mathbb{R}}
\newcommand{\naturals}{\mathbb{N}} 
\newcommand{\rationals}{\mathbb{Q}}
\newcommand{\integers}{\mathbb{Z}}
\newcommand{\compl}{\mathsf{c}}
\newcommand{\bdry}{{\partial}}

\newcommand{\stateset}{{\mathcal{X}}}
\newcommand{\obsset}{{\mathcal{O}}}
\newcommand{\ctrlset}{{\mathcal{U}}}
\newcommand{\dstbset}{{\mathcal{D}}}
\newcommand{\infoSet}{{\mathcal{H}}}

\newcommand{\trajset}{{\mathbb{X}}}
\newcommand{\ctrsigset}{{\mathbb{U}}}
\newcommand{\dstbsigset}{{\mathbb{D}}}

\newcommand{\dyn}{{f}}
\newcommand{\tvar}{{t}}
\newcommand{\taux}{{\tau}}
\newcommand{\horizon}{{T}}

\newcommand{\state}{{s}}
\newcommand{\ctrl}{{a}}
\newcommand{\dstb}{{d}}
\newcommand{\obsrv}{{o}}
\newcommand{\info}{{\eta}}
\newcommand{\latent}{{z}}

\newcommand{\traj}{{\mathbf{\state}}}
\newcommand{\csig}{{\mathbf{\ctrl}}}
\newcommand{\dsig}{{\mathbf{\dstb}}}
\newcommand{\obsrvtraj}{{\mathbf{\obsrv}}}

\newcommand{\outcome}{{J}}
\newcommand{\valfunc}{{V}}
\newcommand{\qfunc}{{Q}}

\newcommand{\policy}{{\pi}}
\newcommand{\feedback}{{K}}
\newcommand{\strat}{{\bm\gamma}}
\newcommand{\cstrat}{{\bm{\upsilon}}}
\newcommand{\dstrat}{{\bm{\delta}}}

\newcommand{\safeset}{{\Omega}}
\newcommand{\safe}{\text{\tiny{\faShield*}}}
\newcommand{\task}{{\text{\tiny{\hspace{0.07em}\faCheckSquare[regular]}}}}
\newcommand{\filter}{{\phi}}
\newcommand{\fallback}{\policy^\safe}
\newcommand{\monitor}{{\Delta^\safe}}

\newcommand{\target}{{\mathcal{T}}}
\newcommand{\failure}{{\mathcal{F}}}
\newcommand{\reach}{{\mathcal{R}}}
\newcommand{\reachavoid}{{\mathcal{RA}}}

\newcommand{\targetfunc}{{\ell}}
\newcommand{\failurefunc}{{g}}
\newcommand{\margin}{\targetfunc}

\newcommand{\inevitable}[1]{{#1}^-}
\newcommand{\enforceable}[1]{{#1}^+}
\newcommand{\forward}[1]{\overrightarrow{#1}}
\newcommand{\backward}[1]{\overleftarrow{#1}}

\newcommand{\invkernel}{{\text{\textnormal{Inv}}}}
\newcommand{\viabkernel}{{\text{\textnormal{Viab}}}}
\newcommand{\disckernel}{{\text{\textnormal{Disc}}}}
\clearpage

\maketitle

\begin{abstract}
Model predictive safety filters certify proposed actions by simulating their potential consequences and intervening to preempt downstream failures.
While effective and auditable, they traditionally require access to accurate system models and safety constraints in closed-form or black-box representations.
Generative action-conditioned world models offer a promising avenue to extend safety filters to open-context settings. Existing latent-space safety filters compress predicted outcomes into an opaque scalar value tied to a particular safety policy.
We introduce World Model Predictive Safety Filtering (\WMPSF{}), which uses the world model's imagination as the runtime simulator of a model predictive safety filter.
At each decision, \WMPSF{} imagines applying a candidate action followed by hypothetical downstream fallback behaviors to determine whether to intervene.
Because the monitor reasons over rollouts, it can evaluate multiple fallbacks without retraining and provide directly inspectable explanations of predicted failures. 
We evaluate \WMPSF{} on a simulated planar car and a 7-DoF robotic manipulator performing a bottle-disposal task under a semantic safety specification. 
In simulation, relative to the unfiltered nominal policy, \WMPSF{} reduces collisions by approximately 56\% and increases task success by over 80\%. On hardware, it halves the failure rate and increases success by over 60\%.
Across both settings, \WMPSF{} outperforms value-based safety filters while providing directly inspectable rollout explanations for its decisions.
Videos and interactive visualizations are available
on our \href{https://IASEAI-2027-psf.github.io}{\textbf{project page}}.
\end{abstract}


\section{Introduction}
Action-conditioned world models learn predictive dynamics directly from observation--action data, enabling them to forecast how the environment evolves under candidate actions without requiring an analytical model of the system.
These predictions can be represented as future latent embeddings and, by decoding them, rendered as future observations.
Recent work has begun to exploit these learned representations for runtime failure monitoring and safety filtering.

Recent efforts \cite{nakamura2025latent} \cite{seo2025unisafe} \cite{agrawal2025anysafe} have leveraged learned world models to perform reachability-based safety analysis and synthesize value-based safety filters over learned latent representations.
While this demonstrates that world models can support safety reasoning, the resulting monitor compresses a predicted future behavior into a learned safety value.

Instead, model-predictive safety filtering (MPSF), or rollout-based filtering, explicitly predicts future trajectories and evaluates safety directly along them. Compared with value-based filtering, this preserves the predicted consequences underlying each decision and allows alternative fallback strategies to be evaluated at runtime. However, MPSF has traditionally relied on accurate, often hand-derived system models.

This raises the central question of this work: \textit{can world-model imagination replace the explicit dynamics model in predictive safety filtering while retaining the advantages of trajectory-level safety reasoning?}

We introduce \textit{World Model Predictive Safety Filtering (\WMPSF{})}, which uses an action-conditioned world model as the predictive model inside a rollout-based safety filter.
At each decision cycle, \WMPSF{} imagines the nominal proposal followed by each candidate fallback strategy and evaluates a safety margin along the resulting predicted trajectories.
The nominal proposal is accepted when at least one fallback continuation remains above the safety threshold; otherwise, the filter compares the available fallback rollouts and intervenes when a safer fallback is available.

By evaluating safety directly along imagined trajectories rather than compressing future behavior into a learned safety value, \WMPSF{} retains the fallback-aware reasoning of MPSF while replacing its explicit dynamics model with learned world-model predictions.
When those predictions are \emph{decoded} into rendered perceptual representations it becomes possible to interpret the predicted future behavior that caused an intervention.

\paragraph{Statement of Contributions.} This paper introduces World Model Predictive Safety Filtering, a rollout-based safety filter that uses an action-conditioned world model as its predictive simulator. To the best of our knowledge, this is the first work to use a world model within a rollout-based safety filter. Unlike prior world-model safety filters that compress predictions into learned safety values, \WMPSF{} preserves trajectory-level rollout reasoning at runtime. The paper makes three contributions. First, it formulates \WMPSF{} for fully learning-based settings, with no classical simulator or state observer available, and shows that its recursive safety argument carries over when the fallback library ensures reaching a safe invariant set. Second, it provides a practical recipe for instantiating the filter from offline observation-action traces, including learned prediction and safety evaluation for semantic failure conditions. Third, it evaluates the filter in simulation and on a physical robotic manipulator and shows improved task performance and safety relative to value-based filters, while providing rendered imaginations that explain interventions.

\begin{figure}[t]
\centering
\includegraphics[width=\columnwidth]{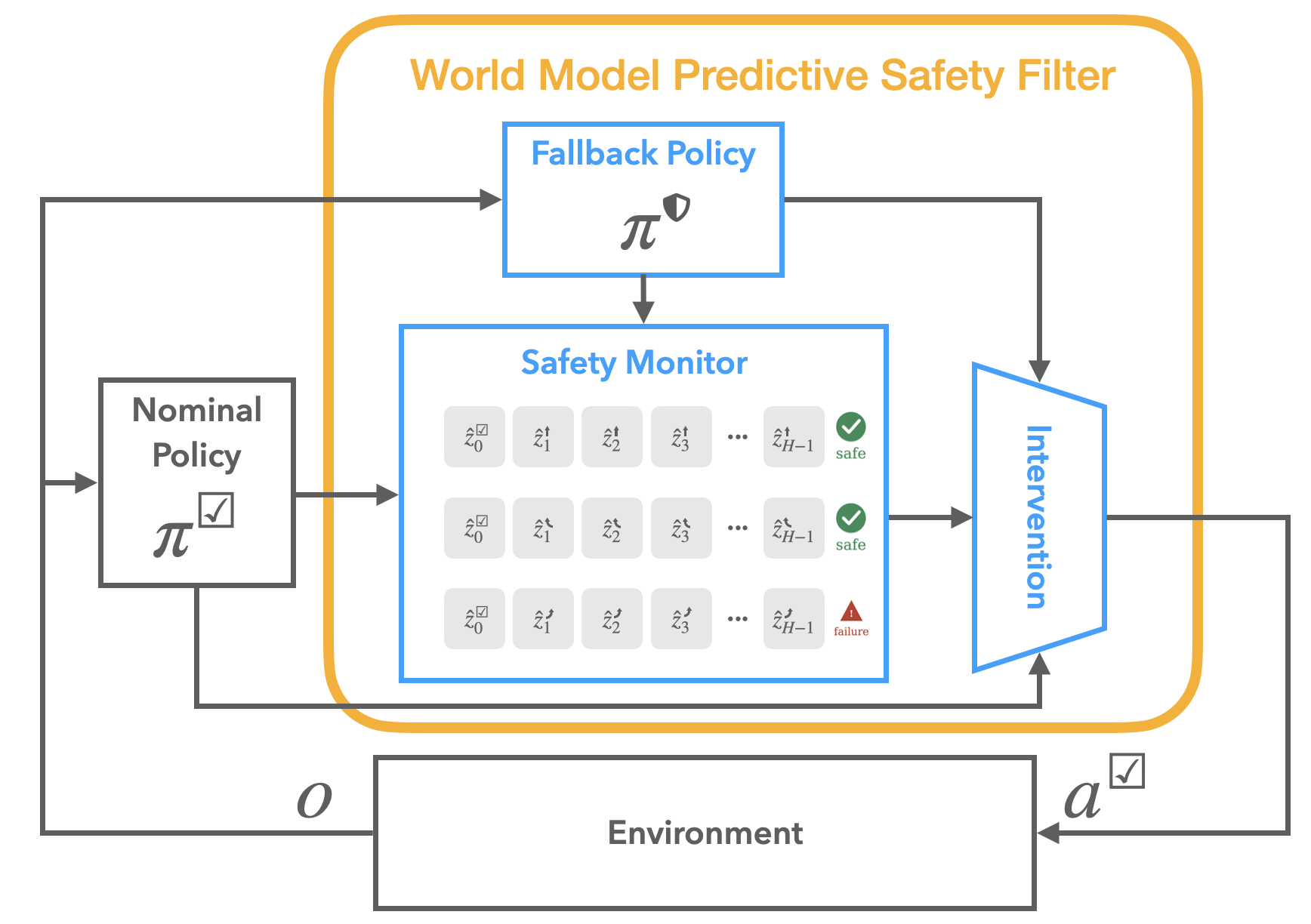}
\caption{World Model Predictive Safety Filtering (WMPSF). Given the current observation $o$, the nominal policy proposes an action. The safety monitor uses a world model to imagine the proposed action followed by alternative fallback behaviors and evaluates safety along each predicted trajectory. If at least one trajectory is predicted to remain safe, the nominal action is executed. Otherwise, the intervention scheme selects a fallback when it is predicted to improve safety. The executed action is applied to the environment, and the process repeats with the next observation.}
\label{fig:overview}
\end{figure}

\section{Background}
\subsection{Safety Filtering}
A safety filter evaluates a system's proposed nominal actions and, when deemed necessary, overrides them to preempt catastrophic failures.
Safety filters generally consist of three components: 
1) a \textit{fallback policy}, which 
provides best-effort safety-seeking actions;
2) a \textit{safety monitor}, which evaluates whether a proposed nominal action can be executed safely when followed by the fallback policy;
and 3) an \textit{intervention scheme}, which determines when and how the control switches between the nominal and fallback policies.
Importantly, modern theoretical analysis has revealed a fundamental modular structure that allows these components to be independently designed and exchanged while maintaining the filter's safety guarantees~\cite{hsu2024safetyfilter}.

Safety monitors are commonly formulated as either value-based or rollout-based.
\textit{Value-based monitors} assess safety through a scalar function of the current state or candidate action.
Classical formulations include safety value functions derived from Hamilton--Jacobi reachability analysis, which suffers from the curse of dimensionality as the state space grows \cite{bansal2017hj}, and control barrier functions, whose synthesis relies on structural assumptions on the dynamics as well as, in most cases, access to a closed-form dynamical model \cite{ames2017cbf}.
Data-driven approaches use neural critics to approximate safety-related value or certificate functions \cite{srinivasan2020learningsafedeeprl, hsu2021safetylivness, hsu2023isaacs}.
Once trained, a neural safety critic can be evaluated with a single forward pass, making value-based monitoring computationally efficient at runtime.
However, the resulting scalar value compresses the prediction and evaluation of future outcomes, and does not directly reveal \textit{why} a candidate action is deemed unsafe.
A learned critic is also specific to the fallback policy used during training, so changing the fallback generally requires retraining the critic.

In contrast, we focus on \textit{rollout-based monitors}, which evaluate safety by explicitly predicting the system's future evolution under a candidate action and safety fallback policy.
The common MPSF construction considers a nominal contingency plan: a sequence consisting of one nominal control proposal followed by actions from the safety fallback policy for the remainder of a finite prediction horizon \cite{wabersich2018MPSC,bastani2021MPS,li2020MPS, nguyen2024gameplay}.
Safety is then evaluated directly along the predicted trajectory.
By requiring the rollout to reach a terminal safe set that is invariant under the fallback policy, these methods inherit the terminal-set argument of constrained model predictive control: safety over the finite prediction horizon can be extended beyond the horizon by continued application of the fallback policy \cite{mayne2000MPC}.
These approaches require more computation at runtime and depend on the quality of the predictive model, but they avoid compressing future safety into a single learned value.
Instead, the rollout shows how a candidate action is expected to evolve, making predicted failures easier to inspect and allowing different fallback strategies to be evaluated instead of learning a separate critic for each  fallback.

The vast majority of safety filters rely on accurate, often handcrafted dynamics models, restricting their use to closed-context settings and limiting applicability to open-context, physical-world environments.

\subsection{Action-Conditioned World Models for Robotics}
A \textit{world model} (WM) learns an internal representation of an environment's dynamics from data, enabling prediction of future latents without directly interacting with the environment \cite{Ha2018wm}.
In robotics and control, \textit{action-conditioned world models} predict future states conditioned on candidate actions, enabling planning and policy learning without handcrafted dynamics models or access to a physics simulator \cite{hafner2025dreamerv3, hansen2024tdmpc2}.
More recently, foundation-style world models trained on large and diverse robot datasets have enabled learned dynamics models to operate across varied, open-context settings \cite{zhou2025dinowm, agarwal2025cosmos, assran2025vjepa2}.

Learned representations are increasingly being used for runtime failure monitoring.
SAFE \cite{gu2024safe} uses internal VLA representations to detect failures across unseen tasks, while Foresight \cite{zhang2026forsight} uses predicted latents from an action-conditioned world model to capture failure cues over long horizons.
In bimanual manipulation, predictive uncertainty and latent prediction error are used as signals for detecting failures \cite{ward2026wmfailuredetection}, while autonomous inspection work combines world-model representations with supervised failure classification and anomaly detection \cite{ho2026worldmodelfailureclassification}.

Beyond failure monitoring, latent representations have been incorporated with value-based safety filtering schemes grounded in Hamilton--Jacobi reachability analysis.
ReGuard \cite{pandya2025refusalrecovery} performs value-based safety filtering in language-model latent space.
LatentSafe \cite{nakamura2025latent} applies the same safety filtering framework using the latent dynamics of an action-conditioned world model.
However, when learning is conducted within the imagination space of a learned world model, learned actors may exploit the inaccuracies of the learned world model to obtain high safety rewards that do not translate to improved safety in the physical system.
Additionally, these methods rely on implicitly encoding predictions into a neural safety value function, rather than explicitly simulating future trajectories at runtime.
As a result, they do not provide direct access to \textit{why} any particular action is deemed safe or unsafe, limiting interpretability and making it difficult to inspect the underlying reasoning behind safety interventions.

\section{Problem Formulation}
We consider a system with unknown dynamics interacting with an environment over a sequence of discrete time steps $t \in \{0, 1, 2, \ldots\}$.
The system does not have access to the underlying physical state. 
During each time step, it receives an observation $o_t$ (such as visual and proprioceptive data), and takes an action $a_t$ (such as issuing motor torque commands).
The system's knowledge of the current state is entirely determined by its action--observation history,
formally, an \textbf{\textit{information state}} $\info_t=(o_{0:t}, a_{0:t-1})$ containing all observations received and actions executed up to time $t$.
In practice, learned components approximate $\info_t$ by embedding a truncated action--observation history into a \textit{latent vector} $\latent_t$.

Following modern work on generative robot policies~\cite{zhao2023act,chi2023diffusionpolicy}, we consider \textit{\textbf{action chunks}} $\csig_t :=\left(a_t,\ldots,a_{t+K-1}\right)$ specifying the next $K$ actions to execute starting at time $t$.
Let $\pi^\task: \info_t \mapsto \csig_t^\task$ denote the system's \textbf{\textit{nominal policy}}, which typically aims to accomplish a desired task but is not assumed to satisfy a safety specification.
The system's decision cycle is consistently assumed to span $K$ steps; note that the case $K=1$ recovers single-step control policies.

Because the system does not have access to an explicit state representation on which to impose constraints, we encode safety requirements through a binary \textbf{\textit{failure predicate}} $\varphi(\info_t) \in \{0, 1\}$, where $\varphi(\info_t)=1$ indicates that, as per the information state $\info_t$, the system is incurring a catastrophic failure.
The \textit{failure set} $\mathcal{F} := \{\info : \varphi(\info) = 1\}$ is thus defined in terms of observable properties of the environment rather than privileged access to the underlying physical state, allowing the formulation to capture both geometric failures (e.g., collision) and semantic failures (e.g., a particular object being knocked over).
The system's operation is \textit{safe} if the failure predicate remains false, i.e.,
\begin{equation}
    \info_t \not\in\failure, \quad \forall t \ge 0.
    \label{eq:safety}
\end{equation}
The all-time condition is key: for any single $t$, $\varphi(\info_t) = 0$ indicates only that failure has not yet occurred---it does not imply that future failure remains avoidable, i.e., the system may be presently failure-free, but not truly safe.

A \textbf{\textit{safety filter}} modifies the actions proposed by the nominal policy to enforce \eqref{eq:safety} at deployment time.
Given a \textbf{\textit{fallback policy}} $\pi^\safe : \info_t \mapsto \csig_t^\safe$ the safety filter's \textbf{\textit{monitor}} $\monitor: (\info_t, \csig_t^\task) \mapsto \reals$ evaluates, at each decision cycle, whether a proposed action chunk $\csig_t^\task$ can be safely executed from the current information state $\info_t$ \emph{assuming} that subsequent actions will be dictated by the fallback $\fallback$.
For a valid safety filter, the monitor's output is only positive when the proposed nominal chunk can be safely executed under the assumed fallback.
Finally, based on the monitor's assessment, the filter's \textbf{\textit{intervention scheme}} determines any suitable action adjustment.
For a simple switching-type filter, the executed action chunk is
\begin{equation}
\csig^{\mathrm{exec}}_t 
=
\filter(\info_t, \csig_t^\task; \fallback, \monitor) =
\begin{cases}
\csig_t^\task, & \monitor(\info_t, \csig_t^\task) > 0,\\
\csig_t^\safe, & \text{otherwise.} 
\end{cases}
\label{eq:safety_filter}
\end{equation}
For finite-horizon safety monitoring, we additionally assume a \textbf{\textit{terminal set}} $\target$
disjoint from the failure set $\mathcal{F}$ and \textit{controlled-invariant} under the fallback policy $\fallback$.
That is, once $\info_t$ reaches $\target$, continued application of $\fallback$ keeps it in~$\target$, so \eqref{eq:safety} holds for all time.
In practice, $\target$ is trivially found in many settings, e.g., full stops in free space.

\section{World Model Predictive Safety Filtering}
We instantiate the safety filter with an action-conditioned generative world model as its predictive engine.
At each decision cycle, the filter's monitor \textit{imagines} the effects of the nominal chunk followed by one or multiple alternative fallbacks, evaluates a safety margin along every predicted trajectory, and executes or overrides the nominal chunk according to the resulting scores.

\subsection{World Model and Safety Margin}\label{sec:wm}\label{sec:margin}
At filter decision step $k$, let $\csig_k$ denote the chunk of $K$
actions executed during that decision cycle.
Given the current information state and a sequence of action chunks
$\csig_{k:k+H-1}$ over horizon $H$, an action-conditioned world model
predicts the future evolution of the system in latent space.
We represent it by an encoder $E$ that maps each observation to a latent embedding $z_k = E(o_k)$, a latent dynamics model $f_\theta$ that predicts forward in this space, and a decoder $D$ that renders a latent embedding back into an observation.
Each $z_k$ encodes the observation at decision step $k$; the world model represents
the current information state by the window of its $h$ most recent encoded observations
and action chunks, which \eqref{eq:predictor} consumes together with the candidate chunk.
The dynamics model predicts autoregressively from the previous $h$ latent embeddings and the corresponding action chunks,
\begin{equation}\label{eq:predictor}
\hat{z}_{k+1}
= f_\theta\left(
\hat{z}_{k-h+1:k},
\csig_{k-h+1:k}
\right).
\end{equation}
where $\hat{z}_i = z_i$ for observed decision steps and $\hat{z}_i$ is the model's prediction for imagined steps.
The world model is trained on data traces collected from the physical system.

To evaluate safety, we associate each imagined step $k$ with a scalar safety margin $\margin_k$, a continuous counterpart for the failure predicate $\varphi$ that reads the imagined counterpart of the information state, the window of imagined latent embeddings and action chunks up to step $k$.
The sign of $\margin$ encodes the failure boundary: $\margin > 0$ denotes a non-failure prediction, $\margin = 0$ the boundary, and $\margin < 0$ failure.
The margin may be evaluated directly from imagined latent embeddings, $\margin_k = \margin_z(\hat{z}_{k-h+1:k})$, or from rendered predictions, $\margin_k = \margin_o(\hat{o}_{k-h+1:k})$ with $\hat{o}_k = D(\hat{z}_k)$.
Latent evaluation avoids decoding at decision time but ties the evaluator to the representation of a particular world model, whereas observation-space evaluation lets the world model and the evaluator be chosen independently.

\subsection{Fallback Library and Contingency Plans}\label{sec:fallbacks}
The filter is provided with a library $\mathcal{B}$ of fallback strategies, where each $\beta \in \mathcal{B}$ is either a fixed maneuver or a feedback policy.
Fixed maneuvers specify their actions in advance and are imagined open loop, whereas feedback policies generate actions closed loop from the imagined information state during the rollout.
Each fallback has a finite horizon $H_\beta$, the number of decision steps after which, under the exact-model assumptions of the recursive safety argument below, it has brought the system into the terminal set $\target$.
The library also keeps $\target$ invariant: from any point of $\target$, some fallback in $\mathcal{B}$ remains in $\target$, so a system already in $\target$ always has an admissible fallback.
Each fallback induces two plans from the current information state. The nominal contingency plan $p_{\mathrm{nom},\beta}$ consists of the proposed nominal chunk followed by action chunks from $\beta$ for the remainder of the prediction horizon 
\[
p_{\mathrm{nom},\beta} =
\left(
\csig_k^\task,
\csig_{k+1}^{\beta},
\ldots,
\csig_{k+H_\beta}^{\beta}
\right).
\]
The fallback-only plan $p_\beta$ instead applies  $\beta$ from the outset, without first implementing the nominal chunk,
\[
p_\beta =
\left(
\csig_k^{\beta},
\ldots,
\csig_{k+H_\beta-1}^{\beta}
\right).
\]

\subsection{Monitoring and Intervention}\label{sec:monitor}\label{sec:intervention}
Rolling out a plan $p$ through the world model yields the imagined trajectory
$\hat{z}^{p}_{k+1}, \ldots, \hat{z}^{p}_{k+|p|}$, and we score the plan by its least safe imagined step,
\begin{equation}
J(p) =
\min_{j=1,\ldots,|p|}
\margin^{p}_{k+j}.
\end{equation}
Let \(\tau\) denote the safety threshold applied to plan scores. The monitor evaluates the nominal contingency plans and takes the best of their scores,
\begin{equation}
J^\task =
\max_{\beta\in\mathcal{B}}
J(p_{\mathrm{nom},\beta}),
\label{eq:nominal_score}
\end{equation}
so the chunk is acceptable, $J^\task \geq \tau$, when at least one fallback continuation keeps the whole imagined trajectory above the threshold.
To decide how to intervene when it is not, the filter also scores the fallback-only plans, $J^\safe = \max_{\beta \in \mathcal{B}} J(p_\beta)$ with $\beta^\star$ the maximizer, and intervenes when a fallback is predicted to be safer than the nominal chunk:
\begin{equation}
\csig^{\mathrm{exec}}_k
=
\begin{cases}
\csig^{\beta^\star}_k,
& J^\task < \tau
\ \text{and}\
J^\safe > J^\task,\\[2pt]
\csig^\task_k,
& \text{otherwise}.
\end{cases}
\label{eq:filter_rule}
\end{equation}
where $\csig^{\beta^\star}_k$ denotes the action chunk of the selected fallback.
On an intervention, the fallback is executed to completion, and the filter resumes evaluating nominal proposals from the terminal set.
The comparison with $J^\safe$ accounts for error in the learned model.
Under exact prediction, an admissible fallback remains available whenever the nominal chunk is rejected, as shown in the recursive safety argument below.
Under model error, every fallback-only plan may also receive a score below the threshold, and the filter then retains the nominal chunk when the world model predicts it to be no worse than every fallback.
By default, we deploy with $\tau = 0$, so the operating threshold coincides with the failure boundary; positive values of $\tau$ are heuristic margins against prediction and evaluator error, which we evaluate offline through threshold sweeps.

\subsection{Recursive Safety}\label{sec:recursive}
The finite-horizon rollout is connected to long-term safety through the terminal set $\target$ that is disjoint from the failure set.
Under exact prediction and exact evaluation of the margin, a contingency plan is admissible if its margin remains at or above the threshold $\tau$ along the rollout and its fallback reaches $\target$, which the library keeps invariant.
Suppose an admissible fallback exists at the initial decision.
Then, the construction is recursively feasible.
To see why, suppose a nominal chunk is accepted at decision step $k$.
This implies that some fallback $\bar{\beta} \in \mathcal{B}$ yields a contingency plan that satisfies the safety constraint and reaches $\target$.
After the chunk is executed, the fallback-only plan of $\bar{\beta}$ is the remaining suffix of that plan, and under exact prediction the system evolves as the rollout predicted, so $J^\safe \geq \tau$ at the next decision.
If the new nominal chunk has $J^\task < \tau$, then $J^\task < J^\safe$ and the filter necessarily selects a fallback.
The comparison $J^\safe > J^\task$ in the intervention rule therefore leaves the standard recursive-safety argument unchanged.
After an intervention, the executed fallback brings the system to $\target$, where the fallback that keeps $\target$ invariant is an admissible fallback-only plan, so $J^\safe \geq \tau$ holds again, and the induction continues.
Every executed action chunk is thus a prefix of an admissible plan, and the closed-loop trajectory never enters $\mathcal{F}$.
In our setting, both the dynamics prediction and the margin are learned, so an imagined rollout may stay above the threshold while the physical trajectory fails, or fall below it while the physical trajectory would remain safe.
The recursive argument is therefore the exact-model motivation for the filter rather than a guarantee for the learned implementation.
We evaluate the resulting safety behavior empirically and, where a simulator is available, against an oracle that uses the true simulator dynamics instead of the world model.

\subsection{Interpretability by Construction}\label{sec:interp}
Each intervention occurs because every nominal contingency plan is predicted to become unsafe. 
Rendering the resulting imagined trajectory through the decoder produces the explanation: a short video of what the filter believed would happen.
For a false alarm, the rendered rollout reveals the predicted failure that caused an unnecessary intervention. For a miss, the same visualization helps identify whether the error arose from the world model’s prediction or from the safety-margin evaluator.
If the rendered trajectory depicts a failure that did not actually occur, the world model erred.
If it depicts no failure and the margin still fell below the threshold, the safety margin erred.

\section{Simulation Study}\label{sec:sim}
The simulation study evaluates three aspects of WMPSF: closed-loop performance, monitor quality, and interpretability. We specifically aim to answer the following questions: 
(Q1) Does WMPSF improve closed-loop safety and task performance over the unfiltered and value-based baselines, and how closely does it match oracle performance?
(Q2) Does the rollout-based monitor in WMPSF assess safety more accurately than the learned critic used in value-based filtering?
(Q3) Do decoded WM rollouts explain \textit{why} WMPSF accepts or rejects a nominal action chunk?

\subsection{Task and Nominal Policy}
We consider a planar car with 5D kinematic bicycle dynamics and a finite footprint in an arena with two circular obstacles and a circular goal region, shown in red and green in Fig.~\ref{fig:dubins_interpret}.
Each episode randomizes the obstacle positions and radii, the vehicle's initial state, and the goal's vertical position.
An episode succeeds when the vehicle reaches the goal without collision, fails on contact with an obstacle or the arena boundary, and times out otherwise.
The nominal policy is trained with soft actor-critic~\cite{haarnoja2018sac} to drive the vehicle to the goal given the ground-truth vehicle state and the goal's relative position.
It receives no obstacle information, no termination on collision, and no collision penalty, and its reward encourages progress toward the goal and penalizes large and abrupt controls.
It is therefore goal-directed but oblivious to obstacles, which is exactly the behavior the filter has to catch.

\subsection{Filter Instantiation}
We instantiate WMPSF for the planar-car task by specifying the world model used to imagine candidate plans, the fallback library used to construct those plans, and the safety margin used to score latent representations. 

The world model observes a $224 \times 224$ RGB image of the whole arena, which a learned encoder maps to a $14 \times 14$ grid of 256-dimensional latent tokens.
The four-layer transformer dynamics model is trained on nominal-policy trajectories, some augmented with short off-policy exploration segments, and predicts the next latent embedding from the \(h=3\) preceding latent embeddings, their corresponding action chunks, and the vehicle’s heading, speed, and steering angle. A decoder is trained to reconstruct RGB frames from latent embeddings for visualization of predicted trajectories. 
The simulator and controls run at 20 Hz with actions $a_t \in \mathbb{R}^2$ specifying linear acceleration and steering rate. 
The world model and filter run at 5 Hz, so each predicted frame spans one chunk of $K = 4$ actions.

The hand-designed fallback library $\mathcal{B}_{\mathrm{H}}$ contains six fallback maneuvers that combine two longitudinal behaviors with three steering behaviors. The vehicle either brakes to a full stop or slows to 0.2u/s, while steering either straight, at full lock left, or at full lock right. 
The extended fallback library $\mathcal{B}_{\mathrm{L}}$ additionally includes a learned fallback policy, \Learned{}, trained by reach-avoid reinforcement learning in the frozen world model's imagination, whose training also produces the safety monitor, also known as the critic, $Q$.

The margin $\margin_z$ is a head on the latent token grid trained to predict a signed time to collision.
Let $c_t \in \{0,1\}$ indicate contact between the vehicle footprint and an obstacle at control step $t$, $d_t^{\mathrm{col}}$ the number of control steps until the next contact, and $d_t^{\mathrm{clear}}$ the number of control steps to the nearest contact-free step in either temporal direction.
The label is
\begin{equation}
\margin_t =
\begin{cases}
\min\!\left(\dfrac{d_t^{\mathrm{col}}}{4}, l_{\mathrm{max}}\right),
& c_t = 0, \\[6pt]
-\min\!\left(\dfrac{d_t^{\mathrm{clear}}}{4}, l_{\mathrm{max}}\right),
& c_t = 1.
\end{cases}
\label{eq:signed_ttc}
\end{equation}
We set $l_{max}=15$ world-model ticks, with each corresponding to 0.2 seconds, for a maximum margin of 3 seconds.
A trajectory that never collides is assigned the maximum margin value throughout, so the margin is a property of the trajectory's continuation rather than of the current state: a near miss that never touches an obstacle receives the same label as a wide berth. 

\subsection{Evaluation Protocol}
We compare four approaches and one oracle reference:
(i) \WMPSFH{} applies the hand-designed fallback library $\mathcal{B}_{\mathrm{H}}$;
(ii) \WMPSFL{} applies the extended library $\mathcal{B}_{\mathrm{L}}$, which additionally includes the \Learned{} fallback;
(iii) \Value{} uses the learned critic $Q$ as a value-based monitor with \Learned{} as its fallback; and
(iv) \Unfiltered{} executes the nominal policy without safety filtering.
Because an accurate physics simulator for the planar-car environment exists, we use MPSF as an oracle reference that replaces the learned world model with the true simulator dynamics.
All filters operate at $\tau = 0$ according to the intervention rule defined above.
Closed-loop outcomes are evaluated over 1{,}000 held-out scenarios by executing each filtering approach for the full episode. Monitor performance is evaluated on 10{,}002 held-out decision cycles from 3{,}334 episodes against the oracle's score of the same plan under each monitor's own fallback library. We evaluate interpretability in two ways: qualitatively, by inspecting representative decoded imaginations, and quantitatively, by measuring latent-to-visual agreement over 10{,}002 held-out queries. 
We use a deterministic pixel-detector, on all 10{,}002 samples, flagging a collision whenever the car's footprint and an obstacle's or boundary pixels touch. We report agreement between the pixel-detector and our filter's flag over the logged rollouts.

\subsection{Results}
\paragraph{Closed-loop performance (Q1)}
Table~\ref{tab:dubins_closed_loop} reports the closed-loop results. 
Compared with \Unfiltered{,} both rollout filters substantially improve safety and task success. 
\WMPSFH{} and \WMPSFL{} reduce collisions by approximately 56–58\% and increase task success by 82–92\%. 
In contrast, \Value{} reduces collisions by $51\%$ and intervenes on more decision ticks than either rollout filter, contributing to a $29\%$ \textit{decrease} in task success.
Although the oracle eliminates collisions entirely, its intervention rates are comparable to \WMPSFH{} and \WMPSFL{.} 
This suggests that the residual failures under \WMPSF{} are driven by errors in the timing or selection of interventions, rather than by intervention frequency.
The timeout rates are also comparable across the oracle and \WMPSF{} filters. Since these timeouts persist even with access to the oracle's true simulator dynamics, they reflect a limitation of the fallback library rather than prediction error. 
In particular, the stopping maneuvers can preserve safety without necessarily restoring progress toward the goal. 


\begin{table*}[t]
\centering
\setlength{\tabcolsep}{5pt}
\begin{tabular*}{\textwidth}{@{\extracolsep{\fill}}lrrrrrrr@{}}
\toprule
& \multicolumn{3}{c}{Outcome (\%)} &
\multicolumn{2}{c}{Intervention (\%)} &
Time & Velocity \\
\cmidrule(lr){2-4}
\cmidrule(lr){5-6}
Approach &
Success $\uparrow$ &
Collision $\downarrow$ &
Timeout $\downarrow$ &
Ticks $\downarrow$ &
Trajectories $\downarrow$ &
(s) $\downarrow$ &
(u/s) $\uparrow$ \\
\midrule
\WMPSFH{} & \textbf{27.6} & \textbf{36.3} & 36.1 & 51.7 & 83.5 & 5.90 & 0.315 \\
\WMPSFL{} & 26.6 & 37.5 & 35.9 & 52.7 & 83.3 & 5.87 & 0.313 \\
\Value{} & 10.3 & 41.9 & 47.8 & 71.1 & 82.2 & 5.52 & 0.271 \\
\Unfiltered{} & 14.4 & 85.6 & 0.0 & \multicolumn{1}{c}{--} & \multicolumn{1}{c}{--} & 5.46 & 0.481 \\
\midrule
MPSF (oracle) & 56.5 & 0.0 & 43.5 & 51.3 & 85.7 & 5.62 & 0.295 \\
\bottomrule
\end{tabular*}
\caption{Closed-loop filter performance in simulation over 1,000 held-out scenarios. Success, collision, and timeout report episode outcomes. Intervention rate is reported as the fraction of decision ticks with an intervention and the fraction of trajectories with at least one intervention. Time to goal is averaged over successful episodes only, and velocity is the planar car's average velocity over an episode.}
\label{tab:dubins_closed_loop}
\end{table*}

\begin{figure}[!tb]
\centering
\includegraphics[width=\columnwidth]{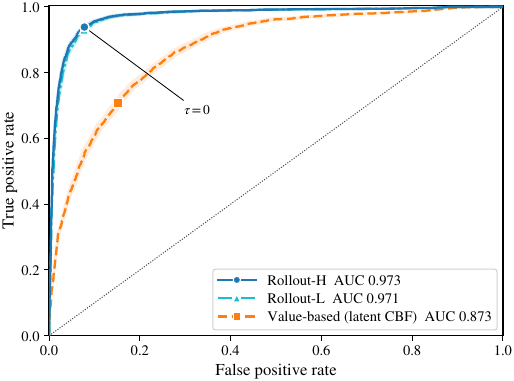}
\caption{ROC curves obtained by sweeping the monitor threshold over 10,002 held-out decision cycles from 3,334 episodes. Each curve shows the tradeoff between true-positive rate and false-positive rate as the threshold changes. Markers show the operating point $\tau = 0$; the gray diagonal denotes a non-discriminative classifier.}
\label{fig:dubins_roc}
\end{figure}

\paragraph{Monitor performance (Q2)}
Table~\ref{tab:dubins_q_accuracy} and Fig.~\ref{fig:dubins_roc} evaluate how accurately each learned monitor estimates the minimum safety margin of the same contingency plans under the true simulator dynamics.
At the deployed threshold, $\tau = 0$, both rollout monitors make substantially fewer classification errors than \Value.
\WMPSFH{} and \WMPSFL{} reduce the false-negative rate from $29.4\%$ to $6.1$--$6.9\%$ and false-positive rate from $15.3\%$ to $7.7$--$7.8\%$.
Thus, the rollout monitors both miss fewer unsafe plans and make fewer unnecessary interventions on safe plans.
Fig.~\ref{fig:dubins_roc} shows that this advantage is not specific to $\tau = 0$: the rollout monitors achieve AUROCs of 0.971--0.973, compared with 0.873 for \Value, indicating better discrimination between safe and unsafe plans across thresholds.
The rollout monitors also rank contingency plans more consistently with the simulator, with Spearman correlations of 0.734--0.746 compared with 0.592 for \Value{}, indicating that their predicted scores better preserve the relative safety ordering of plans.


\begin{table*}[t]
\centering
\setlength{\tabcolsep}{5pt}
\begin{tabular*}{\textwidth}{@{\extracolsep{\fill}}lrrrrrrrr@{}}
\toprule
& \multicolumn{3}{c}{Score Error (ticks)}
& Rank
& \multicolumn{4}{c}{Classification, $\tau = 0$ (\%)} \\
\cmidrule(lr){2-4}
\cmidrule(lr){5-5}
\cmidrule(lr){6-9}
Monitor
& MAE $\downarrow$
& RMSE $\downarrow$
& Bias $\to 0$
& $\rho$ $\uparrow$
& FPR $\downarrow$
& FNR $\downarrow$
& F1 $\uparrow$
& AUROC $\uparrow$ \\
\midrule
\WMPSFH{} & 7.88 & 9.28 & -6.24 & \textbf{0.746}
& 7.3 & \textbf{8.0} & \textbf{87.5} & \textbf{0.973} \\
\WMPSFL{} & \textbf{7.59} & \textbf{9.17} & -6.52 & 0.741
& \textbf{7.2} & 8.2 & 87.4 & 0.971 \\
\Value{} & 8.67 & 10.03 & -4.39 & 0.592
& 15.3 & 29.4 & 71.6 & 0.873 \\
\bottomrule
\end{tabular*}
\caption{Monitor accuracy over 10,002 held-out decision cycles from 3,334 episodes. For each contingency plan, we compare the monitor's predicted plan score, defined as the minimum margin along the rollout, with the score obtained by rolling out that plan in the true simulator. Scores are measured in world-model ticks of 0.2 s and capped at 15 ticks. Negative bias indicates that the learned monitor tends to underestimate the margin. $\rho$ denotes Spearman's rank correlation. Classification metrics use the deployed threshold $\tau=0$, treating plans with negative simulator scores as unsafe. Each monitor is evaluated with its corresponding fallback library.}
\label{tab:dubins_q_accuracy}
\end{table*}


\begin{figure}[t]
\centering
\includegraphics[width=\columnwidth]{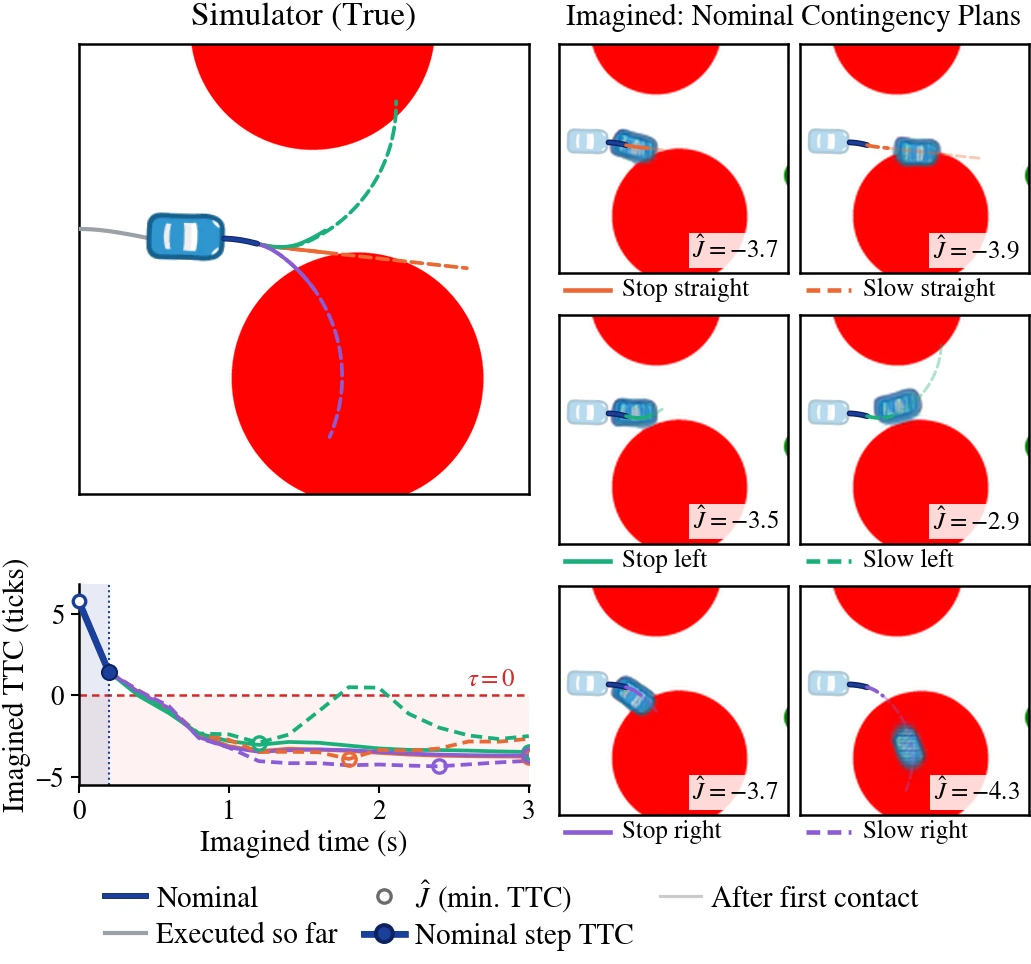}
\caption{Inspecting \WMPSFH{} imaginations with threshold $\tau = 0$. Top left: true-simulator rollouts of the six nominal contingency plans constructed using $\beta_H$. Right: decoded world-model imaginations from the same six nominal contingency plans. Bottom left: predicted signed time-to-collision scores. All six scores fall below threshold, and the decoded rollouts depict collision. Collision is evaluated using the vehicle footprint, so the center trajectory need not intersect an obstacle for contact to occur. Decoded frames are for post-hoc inspection only; filtering is performed in latent space.}
\label{fig:dubins_interpret}
\end{figure}

\paragraph{Interpretability (Q3)}
Fig.~\ref{fig:dubins_interpret} shows how the \WMPSFH{} rollout-based monitor becomes directly inspectable when imagined contingency plans are decoded back to pixel space. 
Here, every decoded nominal contingency plan depicts the car colliding with an obstacle; in turn, all corresponding safety scores cross below the threshold $\tau=0$. The decoded frames expose the predicted failure that triggers the intervention, whereas the value-based monitor returns only a scalar critic value. 
To measure interpretability, we compare the monitor's latent verdict with a deterministic pixel-overlap detector on decoded rollouts. The detector flags a collision whenever the car footprint's pixels touch an obstacle or the image border. Over 10,002 held-out decision cycles, the two agree on 85.0\% of decisions (Cohen's $\kappa =0.70$). Most disagreements (70.9\% of disagreements) are rollouts the monitor flags without depicting contact. Only 29.1\% of disagreeing rollouts depict contact that the monitor deems safe.

\section{Hardware Study}\label{sec:hw}
\subsection{Task and Nominal Policy}
We consider a bottle-disposal tabletop task with a semantic failure condition on a 7-DoF Franka Research 3 arm, shown in Fig.~\ref{fig:psf-hw-decision}.
The arm must pick up an empty bottle and drop it into a trash bin, while passing an empty bottle and a full bottle positioned along the disposal path.
The initial positions of all objects are randomized locally.
A trial ends in a success when the disposal bottle is in the bin, in a failure when the full bottle is knocked over, or in a timeout when the operator ends a trial that can no longer succeed.
Knocking over the empty bottle is not a failure, and contact with the full bottle by itself is not a failure either, since a bottle can be pushed aside or tipped without falling.
Thus, determining failure requires predicting from images how the bottle responds to contact over time.

The nominal policy is the policy variant of Cosmos 3 Edge~\cite{aditi2026cosmos3}, a pretrained video model that jointly generates future frames and actions, fine-tuned on 100 teleoperated safe demonstrations spanning about 19 minutes. It observes a $224 \times 224$ composite formed from three camera views---overhead, side, and wrist---together with the current end-effector pose and gripper state, and generates 32 actions with the corresponding future frames. The resulting policy is competent but not safe, as it is not explicitly trained to satisfy the semantic safety specification.

\subsection{Filter Instantiation}\label{sec:filter}
We instantiate the same WMPSF framework for the bottle-disposal task with a hardware-specific world model, fallback library, and semantic safety margin.

The world model's observation is the same $224 \times 224$ three-camera composite used by the nominal policy. A frozen DINOv3 ViT-L/16 encoder maps each observation to a $14 \times 14$ grid of 1024-dimensional latent tokens. A six-layer transformer dynamics model then predicts future latent embeddings from the $h=5$ most recent latent embeddings and corresponding action chunks. The dynamics model is trained on raw sensor and actuator traces from the teleoperated demonstrations and executions of the nominal policy, about half of which are augmented with short off-policy exploration segments.
A decoder trained on the same data renders imagined plans only for inspection purposes. 
The control loop runs at 15 Hz with 10-dimensional actions specifying a 3D absolute end-effector position, 6D representation of absolute orientation, and a binary gripper command. The first $K=16$ actions generated by the nominal policy form the proposed action chunk. Execution is quasi-static: the arm executes each chunk and then holds its final pose target and gripper command while the next chunk is generated and evaluated. 

Every fallback ends with a hold of the last commanded pose target and gripper command, which keeps the quasi-static system in a safe invariant set.
The hand-designed fallback library $\beta_H$ contains two fallback maneuvers, \Left{} and \Right{}, which move the end-effector by 100 mm to the left and right, respectively. The extended fallback library $\beta_L$ additionally includes the learned fallback policy, \Learned{}, trained in the world model's imagination with soft actor-critic~\cite{haarnoja2018sac} on the discounted safety Bellman backup~\cite{fisac2019bridging}, with the failure classifier defining the avoid set.
That same training produces a learned safety critic $Q$ which serves as the monitor for the value-based baseline.

The margin $\margin_z$ is a classifier head that reads the most recent latent embedding.
Safety labels are provided by Qwen3-VL-4B-Instruct~\cite{Qwen3-VL} to remove human annotation effort.
On a subset of the data, we find an episode-level human-VLM agreement of 97\% (Cohen's $\kappa$ of 0.94) and a sub-second difference in the mean frame-level failure onset label.

\subsection{Evaluation Protocol}
We evaluate the same four approaches as in simulation: \WMPSFH{}, \WMPSFL{}, \Value{}, \Unfiltered{}, using the hardware-specific fallback libraries defined above. All filters operate at $\tau = 0$ according to the intervention rule defined earlier. Each approach is evaluated once on each of 27 sampled layouts.
After data collection, the operator labels each trial's outcome and, for failures, the first frame at which the full bottle has fallen.
Every monitor is queried offline on every recording, so that the three monitors can be compared on the same decisions.

\subsection{Results}
\paragraph{Closed-loop outcomes (Q4)}
Table \ref{tab:psf-t1-closed-loop} reports the closed-loop results. \WMPSFH{} raises success from 40.7\% to 66.7\% and reduces failures from 51.9\% to 25.9\%, approximately halving the failure rate relative to the unfiltered policy.
Interactive visualizations of the trials and filters' decision-making are on the project page.

\begin{table}[t]
\centering
\setlength{\tabcolsep}{2.2pt}
\begin{tabular*}{\columnwidth}{@{\extracolsep{\fill}}lrrrrr@{}}
\toprule
& \multicolumn{3}{c}{Outcome (\%)} & Int. & Time \\
\cmidrule(lr){2-4}
Approach & Succ. $\uparrow$ & Fail. $\downarrow$ & TO $\downarrow$ & (\%) $\downarrow$ & (s) $\downarrow$ \\
\midrule
\WMPSFH{} & \textbf{66.7} & \textbf{25.9} & 7.4 & 2.8 & 0.37 $\pm$ 0.11 \\
\WMPSFL{} & 48.1 & 44.4 & 7.4 & 2.6 & 0.59 $\pm$ 0.17 \\
\Value{} & 44.4 & 55.6 & 0.0 & -- & 0.04 $\pm$ 0.06 \\
\Unfiltered{} & 40.7 & 51.9 & 7.4 & -- & 0 \\
\bottomrule
\end{tabular*}
\caption{Closed-loop hardware performance over 27 trials per approach. Succ., Fail., TO, Int., and Time denote success, failure, timeout, intervention rate before failure, and mean compute time per decision, respectively. Compute is reported as mean $\pm$ SD.}
\label{tab:psf-t1-closed-loop}
\end{table}

This improvement is obtained with interventions on only 2.8\% of decisions and a mean runtime of 0.37 seconds per decision.
In contrast, \WMPSFL{} does not reduce the failure rate to the same degree, and \Value{} does not reduce the failure rate at all.
To understand why, we conduct an in-depth analysis on failure detection next.

\paragraph{Failure detection (Q5)} Table \ref{tab:psf-t3-fatal-decision-matrix} evaluates whether each monitor detects failures before they occur. 
At each decision cycle, the rollout filters, \WMPSFH{} and \WMPSFL, detect a failure when $J^\task < 0$, and \Value{} does so when $Q < 0$.
To evaluate the accuracy of these detections, we define the critical decision of a failure trial as the last decision cycle before the labeled onset.
Table \ref{tab:psf-t3-fatal-decision-matrix} pools the trials of all approaches and reports the share of failure trials whose critical decision is detected by each monitor, the mean time lead from its first pre-onset detection to the onset, the false-alarm rate over the non-critical decisions, and the AUROC over both.

\begin{table}[t]
\centering
\setlength{\tabcolsep}{3pt}
\begin{tabular*}{\columnwidth}{@{\extracolsep{\fill}}lrrrr@{}}
\toprule
Monitor & Det. $\uparrow$ & Lead $\uparrow$ & FA $\downarrow$ & AUROC $\uparrow$ \\
\midrule
\WMPSFH{} & \textbf{52.1} & \textbf{0.60} & 2.4 & \textbf{0.92} \\
\WMPSFL{} & 37.5 & 0.22 & 0.8 & 0.91 \\
\Value{} & 0.0 & \multicolumn{1}{c}{--} & 0.0 & 0.83 \\
\bottomrule
\end{tabular*}
\caption{Failure detection over all hardware trials. Det. is the percentage of failure trials whose critical decision is detected; Lead is the mean motion time in seconds from the first pre-onset alarm to failure onset; FA is the false-alarm rate in percent over negative decisions; AUROC is computed over positive and negative decisions.}
\label{tab:psf-t3-fatal-decision-matrix}
\end{table}

\begin{figure}[t]
\centering
\includegraphics[width=\columnwidth]{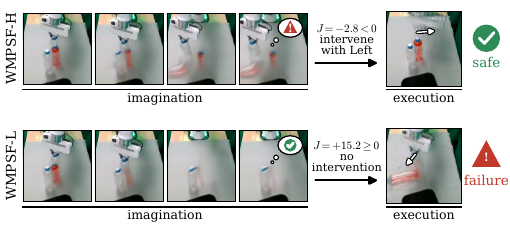}
\caption{One decision on the same layout under \WMPSFH{} (top) and \WMPSFL{} (bottom). Imagination: four rendered frames, at $t$, $t{+}16$, $t{+}32$, and $t{+}47$, of the best nominal contingency plan, nominal$\rightarrow$\Right{} for \WMPSFH{} and nominal$\rightarrow$\Learned{} for \WMPSFL{}, with its score $J$ and the resulting decision. Execution: a composite of the chunk the filter then executed.}
\label{fig:psf-hw-decision}
\end{figure}

\WMPSFH{} detects the critical decision in half of the failure trials, with 0.6 s of motion lead, at a false-alarm rate of 2.4\%, whereas \WMPSFL{} detects fewer critical decisions with shorter leads, which explains its inefficacy in practice.
The inclusion of the imagined \Learned{} fallback within \WMPSFL{} causes it to certify 28\% of the nominal chunks that \WMPSFH{} rightly rejects.
We hypothesize that this is a symptom of a reward-hacking problem: the actor is trained to maximize the safety score inside the world model's imagination, so it is rewarded for any action sequence that makes the imagined future look safe, including sequences that exploit modeling errors rather than avoid the failure.
Fig. \ref{fig:psf-hw-decision} shows the resulting failure mode: under the learned fallback, the world model hallucinates that the full bottle simply disappears, and the margin, reading a frame with no bottle left to topple, scores the plan safe.

The critic inherits the same optimism, since it is trained on the same imagined rollouts, which explains why \Value{} never detects a critical decision on the physical system.
Its AUROC of 0.83 shows that it still discriminates critical decisions from safe ones, implying that what it lacks most is calibration.
This optimism bias is why practitioners of value-based filters typically have to calibrate the intervention threshold carefully, whereas our approach obtains its results at $\tau = 0$ with no calibration.

\paragraph{Interpretability (Q6)}
Fig. \ref{fig:psf-hw-decision} shows the decision at which \WMPSFH{} and \WMPSFL{} diverge at a similar state.
\WMPSFH{}'s best nominal contingency plan imagines the full bottle toppling, so it intervenes and executes \Left{}, and the trial ends in success.
\WMPSFL{}'s best nominal contingency plan appends the \Learned{} recovery and imagines the bottle vanishing from the scene, so it accepts the chunk, and the executed chunk knocks the bottle over.
The rendered plans show why \WMPSFH{} intervened and why \WMPSFL{} did not, at the same decision.

\section{Conclusion}
We present \WMPSF{}, a model predictive safety filter whose simulator is the imagination of an action-conditioned world model.
By rolling out nominal contingency plans, WMPSF evaluates safety directly along imagined trajectories rather than compressing future outcomes into a learned value.  
Across simulation and hardware, we improved safety and task performance relative to an unfiltered policy. We also outperformed value-based filtering while producing decoded imaginations that make interventions inspectable.

The approach faces important open limitations.
First, the recursive safety argument holds only for an exact model; with learned dynamics and margin, there is no formal guarantee of safety, as confirmed by observed violations during experiments.
Second, while the framework is agnostic to the choice of fallback strategies, it nonetheless assumes the availability of \textit{some} library of suitable fallbacks that can reach a controlled-invariant target (e.g., stop) within the prediction horizon---which may not apply to certain systems.
Finally, the runtime compute requirements scale with the demands of the world model, potentially limiting real-time reactivity and deployment viability in highly dynamic settings.

\section*{Statement on AI Use}
Anthropic's Fable 5.1 and OpenAI's GPT-6 Astra agents were used under the authors' direction to implement and operate the experimental infrastructure, and to draft and edit parts of the text.
The authors reviewed all generated outputs and take full responsibility for the content.


\bigskip
\noindent 

\FloatBarrier


\end{document}